\RequirePackage{fix-cm}
\PassOptionsToPackage{numbers,sort&compress}{natbib}
\documentclass{article}
\ifdefined\pdfinfoomitdate\pdfinfoomitdate=1\relax\fi

\usepackage[preprint]{neurips_2026}
\makeatletter
\renewcommand{\@notice}{}
\makeatother

\usepackage[utf8]{inputenc}
\usepackage[T1]{fontenc}
\usepackage{microtype}
\usepackage{graphicx}
\usepackage{booktabs}
\usepackage{tabularx}
\usepackage{array}
\usepackage{makecell}
\usepackage{multirow}
\usepackage{enumitem}
\usepackage{amsmath}
\usepackage{amssymb}
\usepackage{tikz}
\usepackage{float}
\usepackage{needspace}
\usepackage{pdflscape}
\usepackage{hyperref}
\usepackage[figure]{hypcap}
\usepackage{url}

\usetikzlibrary{arrows.meta,positioning,calc,fit,shapes.geometric}

\newcolumntype{Y}{>{\raggedright\arraybackslash}X}
\newcolumntype{R}{>{\raggedleft\arraybackslash}p{1.55cm}}
\newcolumntype{P}[1]{>{\raggedright\arraybackslash}p{#1}}

\setlist[itemize]{leftmargin=1.5em,itemsep=0.12em,topsep=0.2em}

\definecolor{hdink}{HTML}{30383D}
\definecolor{hdstate}{HTML}{ECF2F4}
\definecolor{hddecision}{HTML}{F7F1E2}
\tikzset{
  stage/.style={draw=hdink,rounded corners=2pt,align=center,inner sep=4pt,
    minimum height=0.82cm,font=\small,fill=white,line width=0.55pt},
  box/.style={stage,text width=2.7cm},
  goodbox/.style={box,fill=hdstate},
  warnbox/.style={box,fill=hddecision},
  flowline/.style={draw=hdink,line width=0.7pt},
  arrow/.style={flowline,-{Latex[length=2.10mm,width=1.48mm]}},
  edgeword/.style={font=\footnotesize,inner sep=1pt,text=hdink}
}

\newcommand{\papertitle}{Is the creator among the commenters? Selective identification with HDAGR}
\newcommand{\encoder}{USER-bge-m3}

\hypersetup{
  hidelinks,
  pdftitle={\papertitle}
}

\title{\papertitle}

\IfFileExists{author_meta.tex}{\author{Maksim Irgiznov\\
Independent Researcher\\
ORCID: \href{https://orcid.org/0009-0007-1143-0531}{0009-0007-1143-0531}\\
\texttt{xeonvs@gmail.com}}
}{\author{Anonymous}}

\begin{document}

\maketitle
\suppressfloats[t]

\begin{abstract}
Ranking commenters puts someone first even when no name in the discussion matches the credit for the work.
The Heterogeneous Dialogue Author Ranker (HDAGR) ranks local names and separately decides whether to
recommend one. It uses comment text, order, names and metadata, but sees neither the work nor its credit.
We studied 125,000 online discussions from one private corpus. We trained the rankers from scratch;
text vectors, where used, came from a frozen pretrained encoder. For each ensemble, we chose a
threshold to admit at most 20\% of validation discussions without a matching name and applied it
unchanged to test. HDAGR returned the matching name in 6,438 of the 8,301 test
discussions that contained one (77.56\%), with abstentions included in the denominator. Among discussions
without a match, 786 of 4,199 passed the threshold (18.72\%). Among the 88 such discussions with at
least 101 comments, 47 passed (53.41\%).
In comparisons designed after the HDAGR test result was known, adding pretrained text vectors and
their projection improved identification in a model that pooled comments by name. Retraining HDAGR
without four terms that adjust attention for names and positions yielded one fewer correct match
on the same test. The test set was enriched for matches and overlapped earlier datasets. It does
not independently validate the design or establish performance on previously unseen creators.
\end{abstract}

\section{Introduction}

In the archive studied here, discussion threads can survive even when the creator's credit for the
original work is missing. The comments may give a reviewer a name worth checking. We use threads
with a surviving credit to train and evaluate a model that suggests a commenter or abstains.
The model never sees the credit.

\paragraph{A synthetic discussion.}
Suppose three local commenters write, in this order:
\begin{quote}
\textbf{A:} Why does the same red mark appear twice?\\
\textbf{B:} The second one draws your eye back to the first.\\
\textbf{C:} I took the second mark out of an early version, then put it back.
\end{quote}
In this invented example C made the work and is credited as C. B offers a convincing explanation without being its creator.
That fact is given to the reader, not the model. The Heterogeneous Dialogue Author Ranker (HDAGR)
scores whether a matching name is present separately from ranking the names. A thread can clear the
presence threshold even when the wrong name ranks first: here, that could mean suggesting B. If the score falls below the
threshold, no one is proposed, even though C commented. These are possible decisions, not measured outputs.

When a matching name is present, the model can miss it by abstaining or by suggesting the wrong
commenter. A thread with no match can also pass the threshold. We count these errors separately
and compare how often the models admit discussions with no match, particularly long ones.

\paragraph{Related work.}
Author diarization asks who wrote each comment \citep{boenninghoff2024whowrotewhen}. Here the
speaker names are given; we ask whether one matches the credit. Open-set identification distinguishes
a correct return at a given rank from a false return when there is no match \citep{grother2011irex}.
Our candidates change from thread to thread, and the threshold applies to the thread, not to one name.
Selective classification trades coverage for fewer errors by abstaining \citep{geifman2017selectiveclassificationdeepneural}.
We limit the fraction of negative validation threads admitted, not the error rate among recommendations.
Neyman--Pearson methods can bound a population false-positive rate with a specified probability
\citep{tong2018np}; our empirical limit gives no such guarantee.

\section{Task, data, and evaluation protocol}

We label whole discussions using the archival credit. A thread is \emph{positive} if a nonempty
local name matches that credit after lowercasing only, and \emph{negative} if no name matches.
Without a credit the thread is unlabelled. A creator may use a different name, and a matching
name does not verify identity. The model sees neither the credit nor a separate sample of the creator's writing.

Let \(g\) denote a thread containing \(m_g\) comments, with ordered sequence
\[
  C_g = \bigl((r_i, n_i, x_i, t_i, d_i)\bigr)_{i=1}^{m_g},
\]
where \(r_i\) is comment row \(i\), \(x_i\) its text, \(t_i\) its timing and order, and \(d_i\) its
recorded rating and gender category. The displayed name (nick) \(n_i\) is lowercased at fitting
and inference, preserving whitespace and accents. Each distinct nick is one candidate within this
thread: \(N_g = \mathrm{unique}(\{n_i\}_{i=1}^{m_g})\).
HDAGR scores the discussion for presence, \(s_{\mathrm{present}}(g)\), and scores each nick,
\(s_{\mathrm{nick}}(n \mid g)\), and row, \(s_{\mathrm{row}}(r_i \mid g)\). Let \(\tau\) be the
presence threshold selected on validation. If \(s_{\mathrm{present}}(g)\geq\tau\), the discussion is
admitted and the highest-ranked candidate is returned. Below \(\tau\) the model abstains.

\begin{figure}[H]
  \centering
  \resizebox{0.95\linewidth}{!}{\begin{tikzpicture}
  \node[box,text width=2.15cm] (thread) at (0,0) {Ordered comments,\\nicks and metadata};
  \node[box,text width=2.6cm] (mix) at (3.15,0) {Across HDAGR fits,\\blend separately for\\presence and each nick};
  \node[goodbox,text width=2.7cm] (admit) at (8.60,.78) {Admit: return the\\top-ranked candidate};
  \node[box,text width=2.7cm] (abstain) at (8.60,-.78) {Abstain:\\no candidate};
  \coordinate (fork) at (4.8,0);
  \draw[arrow] (thread) -- (mix);
  \draw[flowline] (mix.east) -- (fork);
  \draw[arrow] (fork) |- node[pos=.73,above,edgeword] {\(s_{\rm present}\geq\tau\)} (admit.west);
  \draw[arrow] (fork) |- node[pos=.73,below,edgeword] {\(s_{\rm present}<\tau\)} (abstain.west);
\end{tikzpicture}}
  \caption{The fixed ensemble mixes component scores separately for presence and for each candidate. The validation-selected threshold \(\tau\) controls admission. An admitted thread returns its first-ranked candidate, which can be empty; abstention is not an absence label.}
  \label{fig:task}
\end{figure}
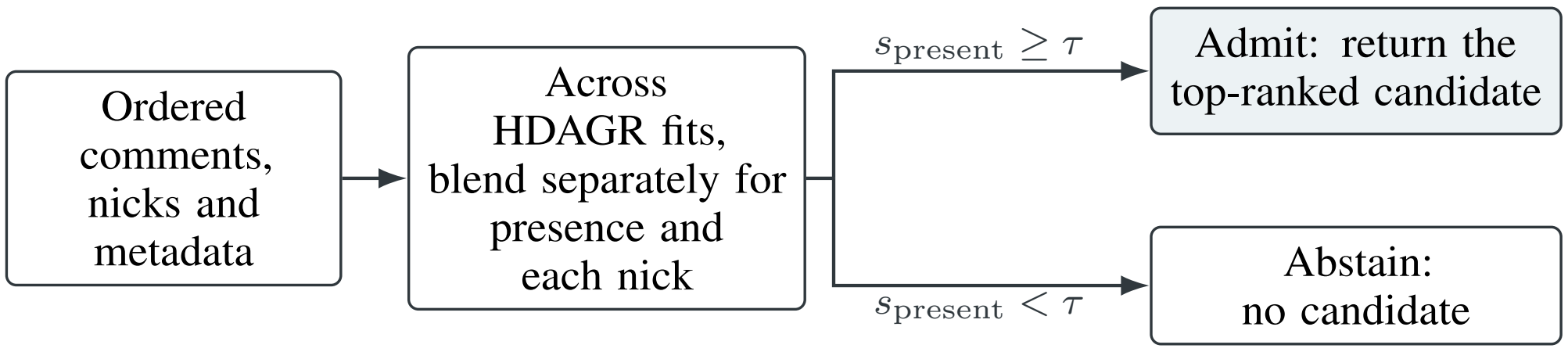

A positive row carries the matching nick; a nick is positive if any of its rows is positive. Missing
or empty names share one empty candidate if observed. If it ranks first in a thread that passes the
gate, the admission still counts, but there is no name to display and no fallback to the runner-up.
Neither validation nor test contained an empty candidate. Figure~\ref{fig:task} shows how four
separately trained models contribute to the two decisions. The original work, its title and credit,
external profiles, linked author identities and review annotations are not inputs.

\subsection{Corpus and evaluation splits}

We compiled the corpus from publicly accessible archived snapshots of online discussions.
The creator credits recorded in those snapshots served as reference labels.
We report aggregate results and use a synthetic example; we do not release the corpus or
quote original comments.

Eligible discussions had a nonempty creator credit, a recorded web source address and at least one
comment. We sampled 125,000 whole discussions, retaining all 4,100,802 comments and every candidate
in those threads (Table~\ref{tab:cohort}). Each split had quotas for threads with and without a
match and for four lengths (1, 2--10, 11--100 and 101+ comments). Within each stratum the sampler
chose eligible members of the preceding sample first.

\Needspace{3\baselineskip}
A name matched the credit in 4.42\% of the
eligible archive but in 66.41\% of the test set. The quotas also changed the length distribution
within each class, so adjusting only the fraction of matches would not recover the precision of an
unlabelled review queue. Transfer to other collections has not been evaluated.

\Needspace{6\baselineskip}
We linked discussions when their credits shared a recorded creator ID or a name after case folding
and collapsing whitespace. Transitive links formed creator components. No two of the training,
validation and test splits shared a discussion ID or a creator component. The split separates
recorded credits, not verified people: a creator may use an unlinked name. Validation and test contained
3,835 and 3,904 components, respectively.
The median test discussion has 16 comments and 15 candidates; the longest has 1,198 comments. Appendix~\ref{app:exposure} gives the distributions for each split and reports a language check on a random sample of comments.

\begin{table}[!htb]
  \centering\small
  \caption{Archived discussions by split. Positive means a local name matched the credit, not that a person's identity was verified. The last two columns count threads with at least 101 comments by label (+ or $-$). Nested training is part of full training.}
  \label{tab:cohort}
  \begin{tabular}{@{}lrrrrrr@{}}
    \toprule
    Split & Threads & Positive & Negative & Comments & Long + & Long $-$ \\
    \midrule
    Train & 100,000 & 66,666 & 33,334 & 3,242,924 & 5,579 & 746 \\
    Validation & 12,500 & 8,489 & 4,011 & 447,211 & 735 & 91 \\
    Test & 12,500 & 8,301 & 4,199 & 410,667 & 692 & 88 \\
    Nested train & 59,745 & 39,753 & 19,992 & 1,920,469 & 3,286 & 447 \\
    \bottomrule
  \end{tabular}
\end{table}

We held the test split out of fitting, checkpoint selection and threshold selection. The reference
architecture, feature families, training roles and ensemble weights came from earlier development.
We found 9,779 of the 12,500 test discussion IDs (78.23\%) in at least one of two earlier
development or evaluation sets (Appendix~\ref{app:exposure}). The test therefore does not
independently confirm those design choices or establish performance on previously unseen creators.

\begin{figure}[H]
  \centering
  \resizebox{\linewidth}{!}{\begin{tikzpicture}[font=\small]
  \node[box,text width=2.65cm,minimum height=1.97cm] (train) at (0,0) {};
  \node[align=center] at (0,.45) {Training: 100,000};
  \node[stage,text width=2.05cm,minimum height=.56cm,inner sep=2pt,fill=hdstate] at (0,-.28)
    {Nested: 59,745};
  \node[box,text width=3.0cm] (epoch) at (3.72,.45) {Validation: 12,500\\select epochs per fit};
  \node[warnbox,text width=3.0cm] (gate) at (3.72,-1.05) {Same 12,500 threads:\\set ensemble threshold};
  \node[goodbox,text width=2.9cm] (test) at (7.9,0)
    {Test: 12,500\\apply unchanged rule};
  \draw[arrow] (train.east) -- (epoch.west);
  \draw[arrow] (epoch) -- (gate);
  \draw[arrow] (gate.east) -- (test.west);
\end{tikzpicture}}
  \caption{Training subsets and transfer to test. Checkpoint and ensemble threshold selection use the same 12,500 validation discussions. The 20\% cap on the empirical false-positive rate (FPR) applies to validation negatives of all lengths together.}
  \label{fig:evaluation}
\end{figure}
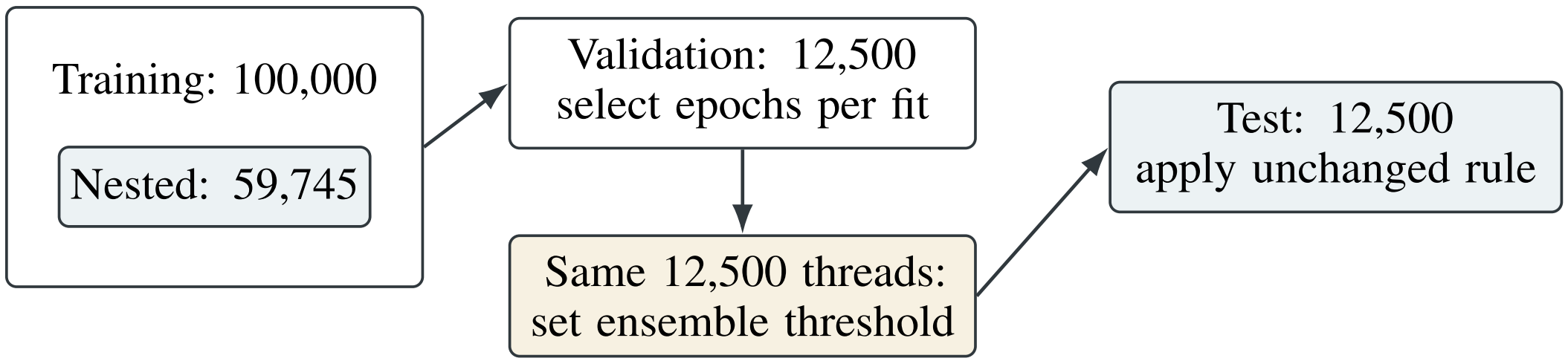

\section{The HDAGR model}

\begin{figure}[H]
  \centering
  \resizebox{\linewidth}{!}{\begingroup%
\definecolor{ink}{HTML}{263438}%
\definecolor{edgeink}{HTML}{4A585A}%
\definecolor{muted}{HTML}{596461}%
\definecolor{teal}{HTML}{32746D}%
\definecolor{pale}{HTML}{DCEEEA}%
\definecolor{amber}{HTML}{945C22}%
\definecolor{warm}{HTML}{F7E9D1}%
\definecolor{mist}{HTML}{F0F2F1}%
\newcommand{\hdSmallFace}{\sffamily\fontsize{7.5}{8.5}\selectfont}%
\newcommand{\hdBodyFace}{\sffamily\fontsize{8.0}{9.6}\selectfont}%
\newcommand{\hdPanelFace}{\sffamily\bfseries\fontsize{9.5}{11}\selectfont}%
\newcommand{\hdRowThree}{{\setlength{\fboxsep}{.45pt}\setlength{\fboxrule}{.35pt}\fbox{3}}}%
\begin{tikzpicture}[x=1mm,y=-1mm,font=\hdBodyFace,text=ink,
  every node/.style={inner sep=0pt,outer sep=0pt},
  block/.style={draw=edgeink,line width=.55pt,rounded corners=.6mm,align=center,inner sep=.8mm},
  row/.style={block,fill=mist,minimum width=9.6mm,minimum height=5.1mm},
  nick/.style={circle,draw=teal,fill=pale,line width=.62pt,minimum size=5.1mm},
  global/.style={diamond,draw=amber,fill=warm,line width=.62pt,minimum width=6.9mm,minimum height=5.2mm,aspect=1.28},
  flow/.style={draw=ink,line width=.62pt,-{Stealth[length=1.5mm,width=1.2mm]}},
  wire/.style={draw=edgeink,line width=.55pt}, rail/.style={draw=ink,line width=.62pt},
  bias/.style={flow,dash pattern=on 2.2pt off 1.35pt}, leader/.style={line width=.48pt,draw=teal!70,densely dotted},
  labeltext/.style={font=\hdSmallFace}, token/.style={font=\hdSmallFace},
  panel/.style={font=\hdPanelFace,anchor=west}]
  \path[use as bounding box] (0,-1) rectangle (137.7,88.8);
  \node[panel] at (.7,2.1) {(a) One HDAGR component};
  \node[panel] at (72.6,2.1) {(b) Inside attention head \(h\)};
  \node[anchor=west,labeltext] at (.7,8.0) {Per comment: frozen text vector + 34 scalar features.};
  \foreach \x/\k/\n in {6.5/1/A,18.3/2/B,30.1/3/A,41.9/4/C}{
     \node[row,token] (r\k) at (\x,14.7) {\ifnum\k=3 \hdRowThree\else\k\fi: \n};}
  \foreach \x/\y/\n in {18.3/29.0/A,18.3/21.7/B,41.9/25.4/C}{
     \node[nick,token] (n\n) at (\x,\y) {\n};}
  \draw[wire] (r1.south)--(nA.north west);
  \draw[wire] (r2.south)--(nB.north);
  \draw[wire] (r3.south)--(nA.north east);
  \draw[wire] (r4.south)--(nC.north);
  \node[align=center,labeltext] at (57.4,14.4) {Learned\\globals};
  \node[global,token] at (53.5,24.3) {\(g_1\)};
  \node[global,token] at (61.8,24.3) {\(g_2\)};
  \node[anchor=west,labeltext] at (.7,35.6) {Initial name state: mean of its comment states.};
  \node[anchor=west,labeltext] at (.7,40.5) {\textbf{Row 3:} position \(2/3\); A contributes 2 comments.};
  \node[anchor=west,labeltext] at (.7,44.9) {Also: time gap, text length and stored rating code.};

  \node[block,fill=white,minimum width=61.1mm,minimum height=6.5mm] (concat) at (32.7,52.3)
    {4 comment + 3 name + 2 global states};
  \node[block,draw=teal,fill=pale,line width=.85pt,minimum width=61.1mm,minimum height=10.4mm]
    (enc) at (32.7,64.1) {\textbf{Relation-aware encoder}\\[-.2mm]{\hdSmallFace 2 layers, 4 attention heads per layer}};
  \draw[flow] (concat.south)--(enc.north);
  \node[block,minimum width=18.4mm,minimum height=9.6mm,fill=mist] (rh) at (10.3,80.3)
    {\textbf{Row head}\\[-.3mm]{\hdSmallFace auxiliary}};
  \node[block,minimum width=18.4mm,minimum height=9.6mm,fill=mist] (nh) at (32.7,80.3)
    {\textbf{Nick head}\\[-.3mm]{\hdSmallFace rank names}};
  \node[block,minimum width=18.4mm,minimum height=9.6mm,fill=mist] (gh) at (55.1,80.3)
    {\textbf{Group head}\\[-.3mm]{\hdSmallFace score presence}};
  \draw[rail] (enc.south)--(32.7,72.4);
  \draw[rail] (10.3,72.4)--(55.1,72.4);
  \foreach \n in {rh,nh,gh}{\draw[flow] (\n.north |- 0,72.4)--(\n.north);}
  \draw[draw=teal!68,line width=.56pt,rounded corners=1mm] (71,6.1) rectangle (137.5,77.1);
  \draw[leader] (enc.north east)--(71,13);
  \draw[leader] (enc.south east)--(71,70);
  \node[labeltext] at (95.1,9.1) {Key node \(j\)};
  \node[rotate=90,labeltext] at (73.5,32.4) {Query node \(i\)};
  \def\ox{80.1}\def\oy{17.2}\def\step{3.35}
  \foreach \t [count=\k from 0] in {1,2,3,4,A,B,C,\(g_1\),\(g_2\)}{
    \node[font=\hdSmallFace] at ({\ox+(\k+.5)*\step},14) {\t};
    \node[font=\hdSmallFace] at (77.9,{\oy+(\k+.5)*\step}) {\ifnum\k=2 \hdRowThree\else\t\fi};}
  \fill[pale] (\ox,\oy) rectangle ({\ox+4*\step},{\oy+4*\step});
  \foreach \k in {0,...,9}{
    \draw[black!31,line width=.26pt] ({\ox+\k*\step},\oy)--({\ox+\k*\step},{\oy+9*\step});
    \draw[black!31,line width=.26pt] (\ox,{\oy+\k*\step})--({\ox+9*\step},{\oy+\k*\step});}
  \foreach \k in {0,4,7,9}{
    \draw[edgeink,line width=.50pt] ({\ox+\k*\step},\oy)--({\ox+\k*\step},{\oy+9*\step});
    \draw[edgeink,line width=.50pt] (\ox,{\oy+\k*\step})--({\ox+9*\step},{\oy+\k*\step});}
  \foreach \i/\j in {0/0,0/2,1/1,2/0,2/2,3/3}{
    \fill[ink] ({\ox+(\j+.5)*\step},{\oy+(\i+.5)*\step}) circle[radius=.57mm];}
  \foreach \i/\j in {0/4,1/5,2/4,3/6}{
    \begin{scope}[shift={({\ox+(\j+.5)*\step},{\oy+(\i+.5)*\step})}]
      \fill[amber] (-.75,-.85)--(.87,0)--(-.75,.85)--cycle;
    \end{scope}
    \begin{scope}[shift={({\ox+(\i+.5)*\step},{\oy+(\j+.5)*\step})}]
      \draw[draw=ink,line width=.48pt] (.75,-.85)--(-.87,0)--(.75,.85)--cycle;
    \end{scope}}
  \node[anchor=west,font=\hdSmallFace\bfseries] at (112.0,17.1) {Bias terms};
  \draw[fill=pale,draw=edgeink,line width=.4pt] (112.3,21.1) rectangle (114.7,23.5);
  \fill[ink] (113.5,28.2) circle[radius=.65mm];
  \fill[amber] (112.65,33.2)--(114.5,34.2)--(112.65,35.2)--cycle;
  \draw[draw=ink,line width=.5pt] (114.4,39.2)--(112.6,40.2)--(114.4,41.2)--cycle;
  \node[anchor=west,labeltext] at (116.1,22.3) {Proximity};
  \node[anchor=west,labeltext] at (116.1,28.2) {Same name};
  \node[anchor=west,labeltext] at (116.1,34.2) {Row to name};
  \node[anchor=west,labeltext] at (116.1,40.2) {Name to row};

  \node[block,fill=mist,minimum width=20mm,minimum height=7mm] (qk) at (84.2,62.2)
    {\(\displaystyle q_i^\top k_j/\sqrt{48}\)};
  \node[circle,draw=ink,fill=white,line width=.65pt,minimum size=5mm] (plus) at (100.85,62.2) {\(+\)};
  \node[block,fill=mist,minimum width=23.8mm,minimum height=7mm] (sm) at (121.3,62.2)
    {\(\operatorname{softmax}_j\)};
  \draw[flow] (qk.east)--(plus.west);
  \draw[flow] (plus.east)--(sm.west);
  \draw[bias] (100.85,47.6)--node[midway,right=1mm,labeltext]{\(B_h(i,j)\)} (plus.north);
  \node[anchor=west,labeltext] at (74,70.1) {Blank cell: no added bias; attention is still allowed.};
  \node[anchor=west,labeltext] at (74,74.2) {All valid nodes can attend to \(g_1,g_2\) and vice versa.};
\end{tikzpicture}%
\endgroup%
}
  \caption{A synthetic thread through one component. (a) A's two comments are counted before the log transform. Table~\ref{tab:features} defines all 34 scalars. All three heads are supervised; only nick and presence scores enter the ensemble decision. (b) For query row~3, key~1 receives both same-name and proximity terms; key~A receives a row-to-name term. The grid shows terms in the pre-softmax bias \(B_h(i,j)\), not measured attention. Each term has a learned coefficient per head and layer.}
  \label{fig:hdagr-blocks}
\end{figure}
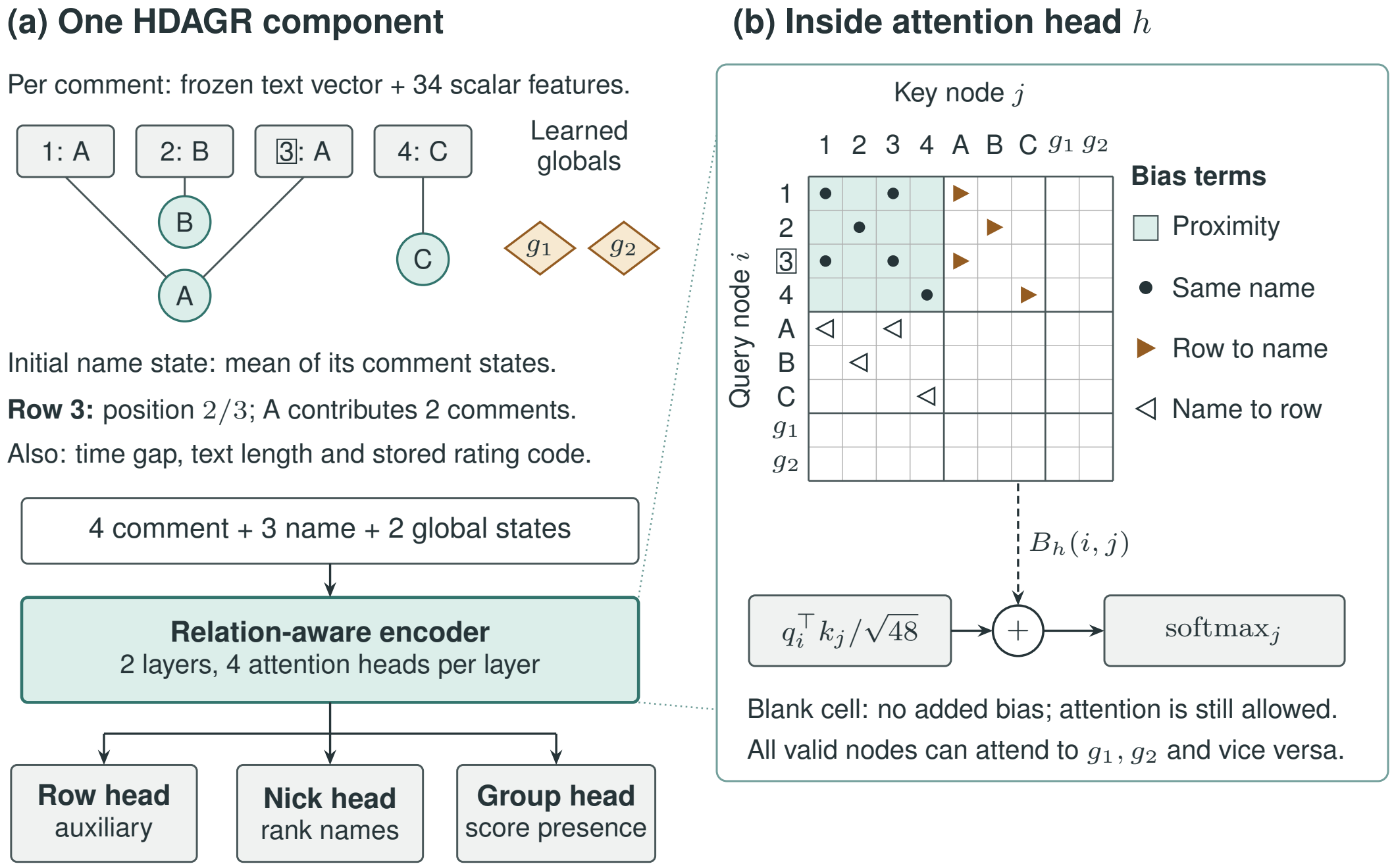

Each local name is one candidate, even if it appears on several comments. In the four-comment
example in Figure~\ref{fig:hdagr-blocks}, A writes the first and third comments. HDAGR keeps a separate node
for each comment so that the two positions and texts remain distinct. Both comments also contribute
to one node for A, the name to be ranked. That name node belongs only to this discussion.

\subsection{Representations, attention, and output heads}

Each HDAGR component adds two learned global nodes to the comment and name nodes. Any valid node can
attend to any other. In the example, the third comment can attend to the first like any other
comment, but their shared name and their distance in the sequence also enter the attention score.
Two further terms link a comment to its name, one in each direction. These four terms change scores
before the softmax; they do not restrict which nodes can interact.
Graphormer also adds structural information to attention, including shortest-path distance
\citep{ying2021graphormer}; the Heterogeneous Graph Transformer instead uses node- and
edge-type-specific transformations \citep{hu2020hgt}.

Each comment has a frozen text vector from \encoder{} \citep{deepvkuserbgem3} and 34 scalar features
(Appendix~\ref{app:features}), including position, comments per participant, elapsed time, text length,
quotation markers and the recorded rating. The comment record supplies a gender category. Separately,
the cleaner counts HTML tags for male or female user icons. Markers for these tags can also reach
the text encoder. Neither source verifies gender or identity.
The architecture has 1,207,399 trainable parameters, hidden
dimension 192, two encoder layers, four heads per layer, dropout 0.12 and two global nodes per component.
During training and scoring the graph included every distinct local name in the thread; the credit
was never used to select candidates. The parameter count excludes the frozen text encoder. With \(T=m_g+|N_g|+2\) nodes,
each head scores \(T^2\) query--key pairs per layer. We did not measure latency or memory use on a representative sample of threads.

For row \(i\), let \(e_i \in \mathbb{R}^{1024}\) be the frozen comment embedding and \(a_i\in\mathbb{R}^{34}\) the
row features standardized on that fit's training rows. Let \(P_e,P_a\) be learned affine projections,
\(\operatorname{LN}\) layer normalization, \(\phi\) the Gaussian error linear unit and \(D\) dropout.
Their projected sum \(z_i\) is the preactivation; \(h_i^0\) is the initial state of comment row \(i\):
\begin{equation}
\label{eq:row-state}
  z_i=P_e(e_i)+P_a\!\left(\operatorname{LN}(a_i)\right),
  \qquad
  h_i^0=D\!\left(\operatorname{LN}(\phi(z_i))\right).
\end{equation}
Each nick starts at the mean of its valid row states. The encoder concatenates the sequence of row states, the sequence of nick states and two learned global tokens along the node axis. Padding is masked.

For any valid nodes \(i\) (query) and \(j\) (key), let \(q_h(i)\) and \(k_h(j)\) be their projections for head \(h\)
of the current layer, of dimension \(d_h=48\). Before the softmax over keys, the head adds four biases
to the scaled dot product \citep{vaswani2017attention}:
\begin{equation}
\label{eq:relation-attention}
\mathrm{score}_h(i,j)
=
\frac{q_h(i)^\top k_h(j)}{\sqrt{d_h}}
+ b_{\mathrm{same},h}(i,j)
+ b_{\mathrm{pos},h}(i,j)
+ b_{\mathrm{row\to nick},h}(i,j)
+ b_{\mathrm{nick\to row},h}(i,j).
\end{equation}
For row \(i\in\{1,\ldots,m_g\}\), its unstandardized relative position is
\(\rho_i=(i-1)/(m_g-1)\) if \(m_g>1\), and zero for a singleton.

\Needspace{4\baselineskip}
For local nick node \(n\) with name \(\nu(n)\),
\(u_{i,n}=\mathbf 1[n_i=\nu(n)]\); the indicator is one when the names match and zero otherwise.
In the first line below \(i,j\) both index rows. In the second line the first argument is the query and the second the key:
\begin{equation}
\label{eq:relation-biases}
\begin{aligned}
b_{\mathrm{same},h}(i,j)&=w_{\mathrm{same},h}\,\mathbf 1[n_i=n_j], &
b_{\mathrm{pos},h}(i,j)&=w_{\mathrm{pos},h}e^{-8|\rho_i-\rho_j|},\\
b_{\mathrm{row\to nick},h}(i,n)&=w_{\mathrm{rn},h}u_{i,n}, &
b_{\mathrm{nick\to row},h}(n,i)&=w_{\mathrm{nr},h}u_{i,n}.
\end{aligned}
\end{equation}
The proximity decay coefficient \(8\) is fixed. The four \(w_{\cdot,h}\) start at zero and are learned separately
for every layer and head; other node-type pairs receive zero for that term. Within each layer, full self-attention
and then a feed-forward network each use dropout on the residual branch, followed by addition and layer normalization.

After the last layer, \(h^{(r)}_{g,i}\) is the state of row \(i\) and \(h^{(n)}_{g,j}\) that of local nick \(j\) in
group \(g\). Bars below denote separate means over valid rows, valid nicks and the two final global states.
The heads produce one unbounded logit per row, per nick and per group:
\begin{equation}
\label{eq:hdagr-heads}
  \ell^{(r)}_{g,i}=f_r\!\left(h^{(r)}_{g,i}\right),\qquad
  \ell^{(n)}_{g,j}=f_n\!\left(h^{(n)}_{g,j}\right),\qquad
  \ell_g=f_g\!\left([\bar h^{(r)}_g\Vert\bar h^{(n)}_g\Vert\bar h^{(\mathrm{glob})}_g]\right),
\end{equation}
where \(f_r\) and \(f_n\) are layer-normalized linear heads, \(f_g\) is a layer-normalized two-layer multilayer
perceptron (576 inputs, 192 hidden units, one output), and
\(\Vert\) denotes concatenation. Applying the sigmoid \(\sigma(\ell)=1/(1+e^{-\ell})\) gives the scores
for one component. The ensemble blends group scores for admission and nick scores for ranking; it
does not use row scores in either decision. The scores are not calibrated probabilities.

\subsection{Training objective}

The loss supervises presence, rows and nicks, and penalizes high scores in negative discussions:
\begin{equation}
\label{eq:hdagr-loss}
\begin{aligned}
\mathcal{L}
&=
\mathcal{L}_{\mathrm{group}}
+0.24\,\mathcal{L}_{\mathrm{row}}
+0.14\,\mathcal{L}_{\mathrm{nick}}
+0.18\,\mathcal{L}_{\mathrm{list}} \\
&\quad
+0.06\,\mathcal{L}_{\mathrm{pair}}
+0.12\,\mathcal{L}_{\mathrm{neg\_group}}
+0.10\,\mathcal{L}_{\mathrm{neg\_row\_max}}
+0.05\,\mathcal{L}_{\mathrm{neg\_margin}},
\end{aligned}
\end{equation}
with focal exponent \(\gamma=0.75\) and negative-group logit margin \(-0.8\). The first three terms
supervise presence, comment labels and nick labels. The next two train the row ranking, over a list
and over positive versus hard-negative pairs. On negative discussions the remaining terms penalize
the group logit, the highest row logit and the group logit relative to the margin.
All fits used these weights; we did not vary individual terms (Appendix~\ref{app:hdagr-details}).

\subsection{Fitting and threshold selection}
\label{sec:selection}

We trained each ranker and its prediction heads from scratch. Where used, the pretrained
\encoder{} text encoder remained frozen. Two reference fits used all 100,000 training discussions;
three used a nested subset of 59,745. One full-set fit was a stability check. Each training subset
supplied its own feature means, scales and class weights. At each epoch we set a validation threshold
that admitted at most 20\% of negatives, excluding a whole score tie if it would exceed the limit.
We chose the earliest epoch maximizing the fraction of \emph{all} validation positives that passed
with the matching name ranked first. Training stopped after four epochs without improvement or at epoch 20.
We fixed this criterion and stopping cap before these fits, after exploratory validation with a
subsequently withdrawn version of the inputs.

We generated fresh reference predictions, giving 66\% weight to the other full-set fit and 34\%
to the three subset fits combined. We selected the ensemble threshold on validation presence scores
and applied it unchanged to test. The 20\% limit was set before fitting, not derived from error costs
or reviewer preferences. Appendix~\ref{app:hdagr-details} gives weights, epochs, tie rule and numerical
precision. Appendix~\ref{sec:exploratory} compares the full-set fits and reports an exploratory
validation-only change to the mixture.

After seeing the reference test result, we specified three control ensembles and four paired
comparisons (Section~\ref{sec:matched}). Each used four fresh fits on the same splits (one full,
three nested), with the same seeds, mixture weights, optimizer, hidden width (192) and candidates.
On validation we chose each control's checkpoints and threshold by the same rule. We locked the
checkpoints and thresholds for all three before scoring any control on test. The comparisons used
the saved reference predictions.

\section{Results}

\subsection{Admission and name selection}
\label{sec:outcomes}

A correct recommendation requires two decisions to be right: the discussion must pass the threshold,
and its matching name must rank first. Of the 8,301 test discussions containing a match, 7,426
passed. In 6,438 of those the matching name ranked first:
\[
  \frac{6{,}438}{8{,}301}
  =\frac{7{,}426}{8{,}301}\times\frac{6{,}438}{7{,}426}
  \quad (77.56\% \simeq 89.46\% \times 86.70\%).
\]
\begin{table}[H]
\centering\small
\caption{Gate and name ranking on all 8,301 positive test discussions. The ranking is defined even when the gate withholds the recommendation.}
\label{tab:gate-rank}
\begin{tabular}{@{}lrrr@{}}
\toprule
Fixed gate & Matching name first & Not first & Total \\
\midrule
Admitted & 6,438 & 988 & 7,426 \\
Not admitted & 446 & 429 & 875 \\
\bottomrule
\end{tabular}
\end{table}

A refusal need not mean that the ranking was wrong. Of the 875 positive discussions on which HDAGR
abstained (10.54\% of the 8,301), it had ranked the matching name first in 446 and another name
first in 429 (Table~\ref{tab:gate-rank}). Another 988 positives (11.90\%) passed the gate with the
wrong name first. The matching name ranked
second or third in 637 of these (64.47\%) and lower in 351. Only the top-ranked name was
returned. Figure~\ref{fig:outcomes} also shows admissions on negatives. Table~\ref{tab:outcomes}
reports both splits, including cases where at least 100 other names appeared before the first
comment under the matching name.

\begin{table}[H]
  \centering\small
  \caption{Fixed ensemble at the same threshold on validation and test. Correct first means the
  discussion was admitted and the top-ranked nick matched the archival credit. Only the first rank is returned; the top-three row is diagnostic. Presence F1 is the harmonic mean of precision and recall at the gate. The last two metrics use the full presence ranking, irrespective of nick rank.}
  \label{tab:outcomes}
  \begin{tabularx}{\linewidth}{@{}Yrr@{}}
    \toprule
    Outcome / reference population & Validation & Test \\
    \midrule
    Correct first / all positives & 6,525/8,489 & 6,438/8,301 \\
    Admitted, credited nick in top three / all positives & 7,191/8,489 & 7,075/8,301 \\
    All admitted / all discussions & 8,315/12,500 & 8,212/12,500 \\
    Admitted positives / all positives & 7,513/8,489 & 7,426/8,301 \\
    No correct first match / admitted positives & 988/7,513 & 988/7,426 \\
    Abstained / all positives & 976/8,489 & 875/8,301 \\
    False admissions / all negatives & 802/4,011 & 786/4,199 \\
    False admissions / negatives with 101+ comments & 39/91 & 47/88 \\
    Correct first / positives: \(\geq 100\) distinct nicks appeared before match & 119/197 & 122/179 \\
    Correct first / top 100 admissions by presence score & 99/100 & 100/100 \\
    Correct first / all admitted discussions & 6,525/8,315 & 6,438/8,212 \\
    \addlinespace
    Presence F1 & 0.8942 & 0.8994 \\
    Average precision for presence & 0.9667 & 0.9676 \\
    Area under the receiver operating characteristic for presence & 0.9293 & 0.9362 \\
    \bottomrule
  \end{tabularx}
\end{table}

\Needspace{14\baselineskip}
\subsection{Yield in the review queue}
The name scores determine whom the reviewer sees within a discussion. The presence scores determine
which admitted discussions the reviewer sees first. Of all 8,212 test admissions, 7,426 contained
a matching name (90.43\%), but it ranked first in only 6,438/8,212 (78.40\%). The 1,774 admissions
without a correct first match (21.60\%) consisted of 786 without a matching name and 988 with a
match ranked below first.

\begin{figure}[H]
  \centering\begin{tikzpicture}[x=.084cm,y=.60cm,font=\small]
  \pgfmathsetmacro{\rightpos}{(6438/8301)*100}
  \pgfmathsetmacro{\wrongpos}{((6438+988)/8301)*100}
  \pgfmathsetmacro{\wrongneg}{(786/4199)*100}
  \node[anchor=east,align=right] at (-2,1.6) {Positive\\\(n=8{,}301\)};
  \node[anchor=east,align=right] at (-2,-.1) {Negative\\\(n=4{,}199\)};
  \foreach \y/\left/\right/\kind/\count in {
    1.6/0/\rightpos/0/{6,438},1.6/\rightpos/\wrongpos/1/{988},
    1.6/\wrongpos/100/2/{875},-.1/0/\wrongneg/1/{786},-.1/\wrongneg/100/2/{3,413}}{
    \ifcase\kind \def\colour{hdink}\def\letter{white}\or
      \def\colour{black!29}\def\letter{black}\or\def\colour{white}\def\letter{black}\fi
    \draw[draw=hdink,fill=\colour,line width=.5pt] (\left,\y-.43) rectangle (\right,\y+.43);
    \node[text=\letter,inner sep=0pt,font=\small] at ({(\left+\right)/2},\y) {\count};
  }
  \foreach \x/\shade/\txt in {0/hdink/{Admit: rank 1 match},40/{black!29}/{Admit: no rank 1 match},86/white/{Abstain}}{
    \draw[draw=hdink,fill=\shade] (\x,3.08) rectangle ++(2.5,.32);
    \node[anchor=west,inner sep=2pt] at (\x+2.7,3.24) {\txt};
  }
  \draw[hdink,line width=.5pt] (0,-1.02)--(100,-1.02);
  \foreach \v in {0,25,50,75,100}{
    \draw[hdink,line width=.5pt] (\v,-1.02)--++(0,-.17);
    \node[anchor=north,font=\footnotesize] at (\v,-1.18) {\v\%};}
\end{tikzpicture}
\par\medskip
\begin{tikzpicture}[x=.00120cm,y=.108cm,font=\small]
  \node[anchor=west,font=\small\bfseries] at (-980,104.1) {Correct names in the first \(k\) test admissions (\%)};
  \foreach \y in {75,80,85,90,95,100}{
    \draw[black!19,line width=.35pt] (0,\y)--(8212,\y);
    \node[anchor=east,font=\footnotesize] at (-85,\y) {\y};}
  \draw[hdink,line width=.5pt] (0,100)--(0,75)--(8212,75);
  \foreach \x/\lab in {0/0,2000/{2,000},4000/{4,000},6000/{6,000},8212/{8,212}}{
    \draw[hdink,line width=.5pt] (\x,75)--(\x,74.3);
    \node[anchor=north,font=\footnotesize] at (\x,74.1) {\lab};}
  \node[anchor=north] at (4106,70.6) {Queue depth \(k\) (admitted discussions)};
  \foreach \start/\stop/\lo/\hi/\last in {
    1/50/100.00/100.00/100.00,51/100/100.00/100.00/100.00,101/150/100.00/100.00/100.00,151/200/100.00/100.00/100.00,201/250/100.00/100.00/100.00,251/300/100.00/100.00/100.00,
    301/350/100.00/100.00/100.00,351/400/100.00/100.00/100.00,401/450/100.00/100.00/100.00,451/500/100.00/100.00/100.00,501/550/100.00/100.00/100.00,551/600/100.00/100.00/100.00,
    601/650/100.00/100.00/100.00,651/700/100.00/100.00/100.00,701/750/100.00/100.00/100.00,751/800/100.00/100.00/100.00,801/850/100.00/100.00/100.00,851/900/100.00/100.00/100.00,
    901/950/100.00/100.00/100.00,951/1000/100.00/100.00/100.00,1001/1050/100.00/100.00/100.00,1051/1100/100.00/100.00/100.00,1101/1150/100.00/100.00/100.00,1151/1200/100.00/100.00/100.00,
    1201/1250/100.00/100.00/100.00,1251/1300/100.00/100.00/100.00,1301/1350/100.00/100.00/100.00,1351/1400/100.00/100.00/100.00,1401/1450/100.00/100.00/100.00,1451/1500/100.00/100.00/100.00,
    1501/1550/100.00/100.00/100.00,1551/1600/99.87/100.00/99.88,1601/1650/99.88/99.88/99.88,1651/1700/99.88/99.88/99.88,1701/1750/99.88/99.89/99.89,1751/1800/99.72/99.89/99.72,
    1801/1850/99.72/99.73/99.73,1851/1900/99.68/99.74/99.68,1901/1950/99.68/99.69/99.69,1951/2000/99.65/99.70/99.65,2001/2050/99.65/99.66/99.66,2051/2100/99.57/99.66/99.57,
    2101/2150/99.53/99.57/99.53,2151/2200/99.50/99.54/99.50,2201/2250/99.50/99.51/99.51,2251/2300/99.48/99.52/99.48,2301/2350/99.40/99.48/99.40,2351/2400/99.33/99.41/99.33,
    2401/2450/99.22/99.33/99.22,2451/2500/99.22/99.24/99.24,2501/2550/99.17/99.25/99.18,2551/2600/99.14/99.18/99.15,2601/2650/99.15/99.17/99.17,2651/2700/99.07/99.17/99.07,
    2701/2750/99.05/99.09/99.05,2751/2800/99.00/99.06/99.00,2801/2850/98.91/99.00/98.91,2851/2900/98.85/98.89/98.86,2901/2950/98.81/98.87/98.81,2951/3000/98.81/98.83/98.83,
    3001/3050/98.75/98.84/98.75,3051/3100/98.75/98.77/98.77,3101/3150/98.73/98.77/98.73,3151/3200/98.62/98.73/98.62,3201/3250/98.52/98.63/98.52,3251/3300/98.39/98.53/98.39,
    3301/3350/98.32/98.39/98.33,3351/3400/98.20/98.33/98.21,3401/3450/98.16/98.21/98.17,3451/3500/98.14/98.18/98.14,3501/3550/98.03/98.14/98.03,3551/3600/97.91/98.03/97.92,
    3601/3650/97.78/97.92/97.78,3651/3700/97.72/97.78/97.73,3701/3750/97.65/97.73/97.65,3751/3800/97.58/97.65/97.58,3801/3850/97.48/97.58/97.48,3851/3900/97.46/97.50/97.46,
    3901/3950/97.34/97.46/97.34,3951/4000/97.10/97.35/97.10,4001/4050/96.94/97.11/96.94,4051/4100/96.77/96.94/96.78,4101/4150/96.67/96.78/96.67,4151/4200/96.58/96.68/96.60,
    4201/4250/96.53/96.58/96.54,4251/4300/96.32/96.54/96.33,4301/4350/96.22/96.33/96.23,4351/4400/96.09/96.24/96.11,4401/4450/95.99/96.12/96.00,4451/4500/95.91/96.00/95.91,
    4501/4550/95.73/95.92/95.74,4551/4600/95.48/95.74/95.48,4601/4650/95.18/95.48/95.18,4651/4700/94.98/95.18/94.98,4701/4750/94.76/94.98/94.76,4751/4800/94.62/94.77/94.62,
    4801/4850/94.47/94.63/94.47,4851/4900/94.34/94.48/94.35,4901/4950/94.17/94.35/94.18,4951/5000/94.05/94.19/94.06,5001/5050/93.82/94.06/93.82,5051/5100/93.56/93.82/93.57,
    5101/5150/93.39/93.56/93.40,5151/5200/93.15/93.40/93.15,5201/5250/92.82/93.14/92.82,5251/5300/92.58/92.82/92.58,5301/5350/92.52/92.59/92.52,5351/5400/92.27/92.51/92.28,
    5401/5450/92.14/92.29/92.15,5451/5500/91.98/92.15/91.98,5501/5550/91.82/91.99/91.82,5551/5600/91.55/91.82/91.55,5601/5650/91.34/91.56/91.35,5651/5700/91.21/91.35/91.21,
    5701/5750/91.01/91.21/91.01,5751/5800/90.75/90.99/90.76,5801/5850/90.58/90.75/90.58,5851/5900/90.38/90.57/90.39,5901/5950/90.14/90.39/90.15,5951/6000/89.85/90.15/89.85,
    6001/6050/89.55/89.86/89.55,6051/6100/89.27/89.56/89.28,6101/6150/89.02/89.28/89.02,6151/6200/88.84/89.01/88.84,6201/6250/88.59/88.84/88.59,6251/6300/88.37/88.59/88.37,
    6301/6350/88.19/88.35/88.19,6351/6400/87.95/88.19/87.95,6401/6450/87.63/87.94/87.63,6451/6500/87.31/87.61/87.31,6501/6550/87.10/87.31/87.10,6551/6600/86.94/87.11/86.95,
    6601/6650/86.70/86.96/86.71,6651/6700/86.41/86.71/86.42,6701/6750/86.18/86.42/86.18,6751/6800/85.91/86.17/85.91,6801/6850/85.62/85.90/85.62,6851/6900/85.36/85.61/85.36,
    6901/6950/85.02/85.37/85.02,6951/7000/84.79/85.03/84.79,7001/7050/84.60/84.79/84.61,7051/7100/84.41/84.60/84.41,7101/7150/84.06/84.40/84.06,7151/7200/83.86/84.06/83.86,
    7201/7250/83.57/83.87/83.57,7251/7300/83.33/83.57/83.34,7301/7350/83.03/83.34/83.03,7351/7400/82.74/83.02/82.74,7401/7450/82.42/82.73/82.42,7451/7500/82.17/82.42/82.17,
    7501/7550/81.87/82.18/81.87,7551/7600/81.51/81.86/81.51,7601/7650/81.37/81.50/81.37,7651/7700/81.09/81.38/81.09,7701/7750/80.84/81.10/80.84,7751/7800/80.54/80.83/80.54,
    7801/7850/80.32/80.53/80.32,7851/7900/80.05/80.32/80.05,7901/7950/79.76/80.04/79.76,7951/8000/79.51/79.76/79.51,8001/8050/79.24/79.50/79.24,8051/8100/79.01/79.24/79.01,
    8101/8150/78.71/79.00/78.71,8151/8200/78.48/78.70/78.48,8201/8212/78.40/78.47/78.40}{
    \fill[hdstate!70!black] (\start,\lo) rectangle (\stop,\hi);
    \draw[hdink,line width=.9pt] (\start,\last)--(\stop,\last);}
  \fill[hdink] (8212,78.40) circle[radius=1.5pt];
  \node[anchor=east,font=\footnotesize] at (7950,78.5) {78.40\%};
\end{tikzpicture}
  \caption{Test decisions and queue yield. Top: each bar spans its own reference class. Bottom: fraction of the first \(k\) admissions whose top-ranked name matches the credit. Admissions are ordered by decreasing presence score, breaking ties by increasing discussion identifier. Every depth through 8,212 is evaluated. In each block of up to 50 depths, the stroke shows the last yield; shading shows the range within the block, not a confidence interval.}
  \label{fig:outcomes}
\end{figure}
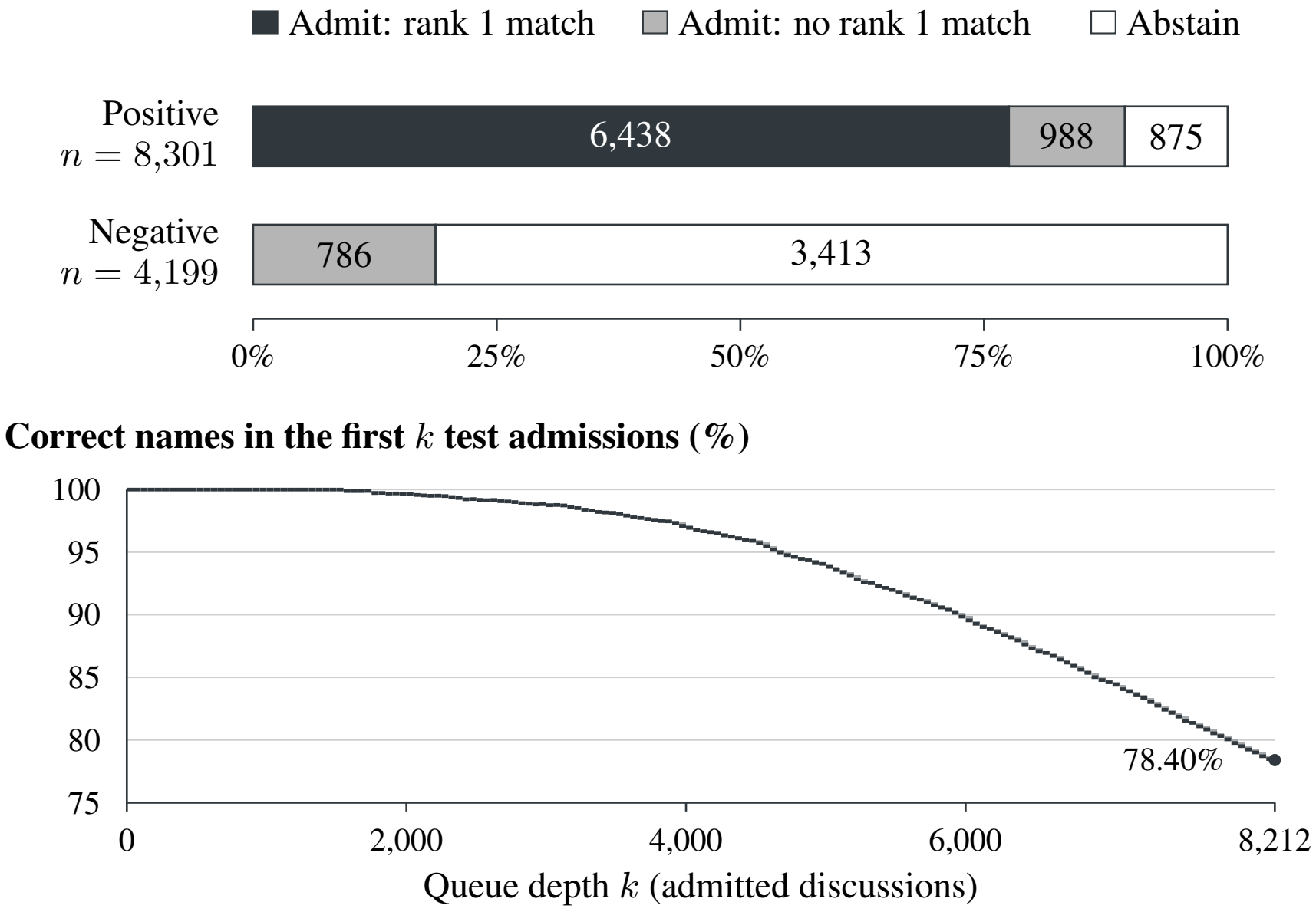

The first 1,000 admissions all had the matching name first. Among the first 4,000, it ranked first
in 3,884 (97.10\%); among the remaining 4,212, it ranked first in 2,554 (60.64\%;
Figure~\ref{fig:outcomes}). This contrast describes the enriched test queue. Depth 4,000 was not
selected as a stopping rule, and neither rate estimates live review yield.

\paragraph{Two ranking rules on the same admissions.}
For each thread admitted by HDAGR, we chose either the first commenter or the most frequent commenter,
breaking frequency ties by first appearance. Among 7,426 admitted positive test discussions these
rules identified 261 (3.51\%) and 1,217 (16.39\%), respectively; HDAGR identified 6,438 (86.70\%).
The validation counts were 360, 1,449 and 6,525 out of 7,513. This comparison tests how to rank
names once a thread has passed HDAGR's gate.

\Needspace{23\baselineskip}
\subsection{False admissions by discussion length}
\begin{figure}[H]
  \centering
  \resizebox{0.95\linewidth}{!}{\begin{tikzpicture}[x=.108cm,y=.61cm,font=\small]
  \node[anchor=east,font=\small\bfseries] at (-23,7.0) {Length / split};
  \node[anchor=east,font=\small\bfseries] at (-2,7.0) {False / negative};
  \draw[hdink,line width=.5pt] (0,0) -- (70,0);
  \foreach \v in {0,10,...,70}{
    \draw[hdink] (\v,0) -- ++(0,-.13);
    \node[below=1.5pt,font=\footnotesize] at (\v,0) {\v};
  }
  \node[below=.42cm] at (35,0) {False admissions (\%)};
  \draw[black!49,line width=.48pt,dash pattern=on 2.4pt off 2pt] (20,0) -- (20,6.65);
  \node[above,font=\footnotesize] at (20,6.65) {20\% overall validation cap};
  \foreach \yy/\title in {5.95/All,3.80/{1--100},1.65/{101+}}{
    \node[anchor=east,font=\small\bfseries] at (-32,\yy-.35) {\title};
  }
  \foreach \yy/\splitname/\a/\b/\n/\marktype/\lo/\hi in {
    5.95/Val./802/4011/{802/4,011}/0/18.64/21.41,5.25/Test/786/4199/{786/4,199}/1/17.23/20.26,
    3.80/Val./763/3920/{763/3,920}/0/18.11/20.85,3.10/Test/739/4111/{739/4,111}/1/16.57/19.46,
    1.65/Val./39/91/{39/91}/0/32.58/53.57,.95/Test/47/88/{47/88}/1/42.70/63.22}{
    \node[anchor=east] at (-22,\yy) {\splitname};
    \node[anchor=east] at (-2,\yy) {\n};
    \pgfmathsetmacro{\rate}{(\a/\b)*100}
    \coordinate (mark) at (\rate,\yy);
    \draw[hdink,line width=.75pt] (\lo,\yy) -- (\hi,\yy);
    \foreach \v in {\lo,\hi} \draw[hdink,line width=.65pt] (\v,\yy-.12) -- (\v,\yy+.12);
    \ifnum\marktype=0
      \fill[hdink] (mark) circle[radius=2.25pt];
    \else
      \draw[hdink,fill=white,line width=.8pt] ([xshift=-2pt,yshift=-2pt]mark)
        rectangle ([xshift=2pt,yshift=2pt]mark);
    \fi
  }
\end{tikzpicture}}
  \caption{False admissions among discussions with no matching name. Counts at left are false admissions over eligible negatives. Each whisker is a pointwise 95\% linked-component interval with the threshold held fixed. Validation intervals describe this selected rule, not uncertainty from choosing it. The dashed line is the overall validation cap, not a subgroup guarantee.}
  \label{fig:negative-length}
\end{figure}
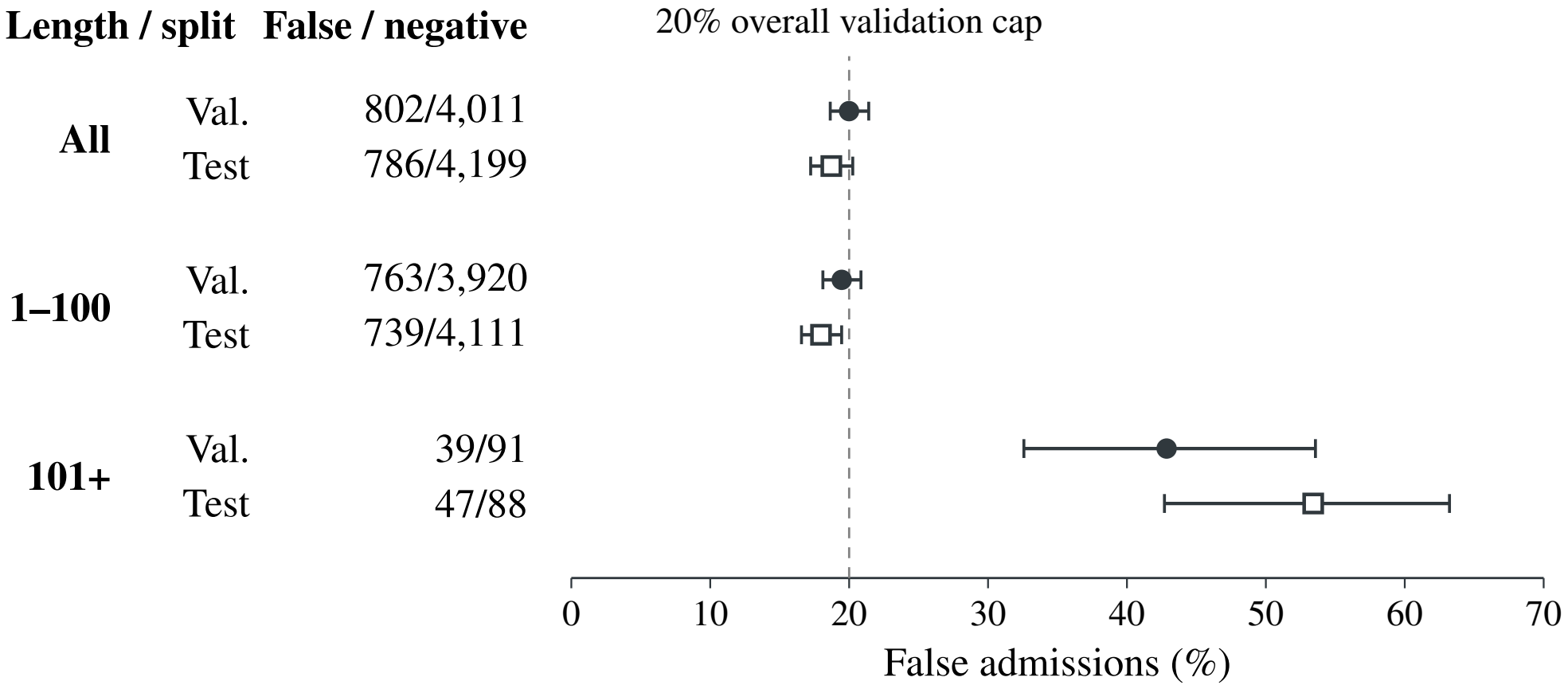

The validation limit applied to negative discussions of all lengths together. On test, HDAGR
admitted 47/88 (53.41\%) of the negatives with at least 101 comments, but only 739 of the 4,111
shorter negatives (17.98\%). Long discussions made up just 88/4,199 (2.10\%) of the test
negatives. The overall rate, \((739+47)/(4{,}111+88)=18.72\%\) after rounding, therefore says
more about short discussions than long ones (Figure~\ref{fig:negative-length}).

\paragraph{Uncertainty at the transferred threshold.}
Discussions linked by the same author records need not be independent. For each rate in
Table~\ref{tab:uncertainty}, we drew as many components as had contributed to that rate, sampling
with replacement (10,000 draws per rate, seed 20260610). Each selected component contributed all its
eligible discussions. We summed each draw's numerator and denominator counts before dividing,
rather than averaging the component rates. The pointwise 95\% percentile intervals keep checkpoints, rankings and
threshold fixed; they omit training and selection variability, the sampling quotas and dependence
between components that share other commenters. The overall FPR interval extends above 20\%:
the validation cap is not a population guarantee. The first 100 admissions are not independent Bernoulli trials.

\begin{table}[H]
  \centering\small
  \caption{Fixed ensemble: test rates at the unchanged validation threshold. Each pointwise interval resamples
  the author components contributing eligible discussions to that row.}
  \label{tab:uncertainty}
  \begin{tabular}{@{}lrrr@{}}
    \toprule
    Endpoint & Components & Test rate (\%) & 95\% interval (\%) \\
    \midrule
    Correct identification / positives & 2,619 & 77.56 & 73.98--80.30 \\
    False admissions / negatives & 2,145 & 18.72 & 17.23--20.26 \\
    False admissions / 101+ negatives (47/88) & 65 & 53.41 & 42.70--63.22 \\
    \bottomrule
  \end{tabular}
\end{table}

\subsection{Text vectors, participant pooling and relation biases}
\label{sec:matched}
To test the text vectors, we compared two models that average comment representations for each
local name. Both use 34 scalar features, including text length and markup counts. Only one adds
the pretrained vectors and their projection. Neither uses attention or global nodes; both score
presence from means and maxima over comments and names (Appendix~\ref{app:pooled}).

A third control keeps HDAGR's full attention and its name nodes, initialized from their comments,
but removes the four biases in Eq.~\ref{eq:relation-biases}. All three controls have newly fitted
row, name and presence heads and their own validation-selected thresholds (Table~\ref{tab:matched-counts}).

\begin{table}[H]
\centering\small
\caption{Retrospective matched controls on the same discussions. Each ensemble uses its own
validation-selected threshold. Correct first counts admissions with the matching name ranked first;
long negatives have at least 101 comments. The last column uses each model's own queue.}
\label{tab:matched-counts}
\begin{tabularx}{\linewidth}{@{}Yrrrr@{}}
\toprule
Model & \makecell[r]{Correct first /\\all positives} & \makecell[r]{False admissions /\\all negatives}
      & \makecell[r]{False admissions /\\long negatives} & \makecell[r]{Correct /\\first 100} \\
\midrule
\multicolumn{5}{@{}l}{\emph{Validation}}\\
HDAGR & 6,525/8,489 & 802/4,011 & 39/91 & 99/100 \\
No relation biases & 6,553/8,489 & 802/4,011 & 35/91 & 100/100 \\
Pooled with text vectors & 6,134/8,489 & 802/4,011 & 47/91 & 99/100 \\
Pooled, scalar features only & 2,881/8,489 & 802/4,011 & 56/91 & 92/100 \\
\addlinespace
\multicolumn{5}{@{}l}{\emph{Test, thresholds unchanged}}\\
HDAGR & 6,438/8,301 & 786/4,199 & 47/88 & 100/100 \\
No relation biases & 6,437/8,301 & 829/4,199 & 42/88 & 100/100 \\
Pooled with text vectors & 6,085/8,301 & 817/4,199 & 54/88 & 100/100 \\
Pooled, scalar features only & 2,815/8,301 & 781/4,199 & 58/88 & 92/100 \\
\bottomrule
\end{tabularx}
\end{table}

Within the pooled model, adding pretrained text vectors and their learned projection raised the test
identification rate by 39.39 percentage points (Table~\ref{tab:matched-pairs}). This does not isolate
the value of pretraining at fixed capacity. HDAGR identified 353 more positives than pooling with
vectors (4.25 points). The two models have the same hidden width but different row encoders,
interactions and output heads: 1,207,399 parameters per HDAGR fit versus 392,519 for pooling with vectors.

Without the four biases, HDAGR identified one fewer of 8,301 positives
(\(-0.01\) points; paired 95\% interval \(-0.47\) to \(+0.48\)). This does not establish equivalence.
Compared with full HDAGR, the version without biases admitted 43 more negatives overall
(\(+1.02\) points among 4,199 negatives), but five fewer among the 88 long negatives
(\(-5.68\) points). These false-admission differences are descriptive; they do not
establish that either version is better. Appendix~\ref{app:matched-diagnostics} compares
abstentions and late candidates.

\begin{table}[H]
\centering\small
\caption{Percentage-point differences in the fraction of all positive discussions admitted with
the matching name ranked first (first model minus second). Brackets give paired 95\% percentile intervals.}
\label{tab:matched-pairs}
\begin{tabularx}{\linewidth}{@{}Yrr@{}}
\toprule
Contrast & Validation & Test \\
\midrule
No relation biases minus HDAGR & \(+0.33\;[-0.20,+0.82]\) & \(-0.01\;[-0.47,+0.48]\) \\
Pooled with text vectors minus HDAGR & \(-4.61\;[-5.57,-3.70]\) & \(-4.25\;[-5.14,-3.45]\) \\
Pooled, scalar features only minus HDAGR & \(-42.93\;[-45.13,-40.80]\) & \(-43.65\;[-45.60,-41.61]\) \\
Pooled with vs.\ without text vectors & \(+38.32\;[+35.97,+40.71]\) & \(+39.39\;[+37.52,+41.21]\) \\
\bottomrule
\end{tabularx}
\end{table}

Each of 1,000 draws sampled the linked components containing positive discussions with replacement
(2,538 on validation; 2,619 on test; seed 20260610), using the same draw for both models. Differences are discussion-weighted;
fits and thresholds stay fixed. Intervals are not adjusted for the four comparisons and omit
training and selection variability. These contrasts are exploratory: the reference test result
was known when the controls were designed.

\subsection{Comparison with a row logistic regression}

Could a linear classifier identify the matching commenter from the same inputs? We fitted one
logistic regression to all 3,242,924 training comments (87,667 with a matching name), using the
frozen text vectors and the same 34 scalars standardized on the full training split. The fit used
inverse-frequency class weights, an unpenalized intercept and an L2 penalty (\(C=1\)).
The target for each comment was whether its local name matched the credit.
Each name took the highest score among its comments; the highest name score also determined
whether the discussion passed the threshold. Only the regression was fitted for this comparison.
Its weights and its threshold, selected under the same 20\% validation cap, were fixed before scoring test; the HDAGR test result
was already known.

On validation, the regression identified 5,067/8,489 positives at 802/4,011 false admissions,
including 13/91 long negatives; 99 of its first 100 admissions were correct. On test it identified
4,933/8,301 positives (59.43\%), compared with 6,438/8,301 (77.56\%) for HDAGR. The difference
was 18.13 percentage points (paired 95\% interval 16.78 to 19.47), using the same linked-component
resampling procedure as above. The regression admitted 815/4,199 negatives overall versus 786/4,199
for HDAGR, but only 16/88 negatives with at least 101 comments versus 47/88 for HDAGR.
For each system, all of its first 100 admissions on the enriched test set had the matching name ranked first. The comparison measures
the difference between complete systems: supervision and score aggregation differ as well as model structure.

\section{Discussion and limitations}
\label{sec:limitations}

HDAGR and its three matched controls admitted between 42/88 (47.73\%, without relation biases) and 58/88
(65.91\%, with scalar features only) of the same long negative test discussions. In training, a name
matched the credit in 5,579/6,325 long discussions (88.21\%) versus 61,087/93,675 shorter ones
(65.21\%). Length or an associated feature could be informative in this sample yet unreliable
on long negatives. The counts do not establish that any model used length this way.

A name mismatch might also reflect a creator using an unlinked name. An independent audit could
sample both admissions and abstentions among long negatives, blind assessors to model scores and
suggested names, and leave genuinely ambiguous cases unresolved.

Even without the four explicit biases, HDAGR still has name nodes, position features and full
attention. The near-identical identification rates do not tell us what would happen without
that remaining structure. The pooled comparison does not identify which words or scalar features
contributed to a correct match.

There were too few eligible discussions to test the models independently on previously unseen
linked authors (Appendix~\ref{app:exposure}). A separate sample from the intended review stream,
with independent reviewer decisions, would be needed to estimate practical yield or time saved.

\paragraph{Privacy and reproducibility.}
Suggesting a commenter as the creator can link their visible name to a work they never claimed as
their own. The scores are intended for human review, not automatic attribution.
We did not evaluate fairness across demographic groups.
Independent internal checks reproduced the counts. Readers can inspect the model specification and
scoring rule but cannot repeat the analysis on the corpus: the roster, comments, names, per-thread
scores, embeddings and checkpoints remain private.

\Needspace{8\baselineskip}
\section{Conclusion}

The participant-pooled model identified more matching names with pretrained text vectors and their
projection than with scalar features alone. HDAGR identified more than either pooled model. Its four
explicit attention biases showed no detectable gain in identification on this test. Correct matches
were less frequent deeper in the HDAGR queue. Compared with the row regression, HDAGR identified
more matching names but also admitted more long discussions without a match. These results concern
archival name agreement on the studied corpus, not verified identity.

\paragraph{Use of artificial intelligence tools.}
Artificial intelligence tools helped prepare experiments, draft the text and diagrams, and check
reported counts and equations against the study records and code. The author is responsible for
the analyses, claims and release decisions.

\begingroup
\setlength{\bibsep}{3pt}
\bibliographystyle{unsrtnat}
\bibliography{references}
\endgroup

\appendix

\section{HDAGR implementation details}
\label{app:hdagr-details}

\subsection{Components, checkpoints and decision precision}
Throughout, \emph{registered} means specified in the project's internal protocol, not an external preregistration.
The identifier 3GT denotes the registered HDAGR ensemble, whose coefficients were fixed before this comparison.
We fitted five components: two on the full 100,000-thread training set (role EL) and three on its 59,745-thread subset (role EK). A numeric suffix distinguishes seeded fits within a role. Each role used its own
train-only scalar means, scales and class weights. The frozen text encoder covered all 2,875,628 distinct
cleaned texts. An earlier input version was withdrawn before its test comparison because its smile-token
count was constant. That version informed the choices in Section~\ref{sec:selection} but supplies no performance estimates.

At each epoch we sorted the \(N\) negative validation discussions by decreasing presence score. Let
\(b=\lfloor 0.20N\rfloor\). We set the threshold to the next representable 64-bit floating-point value above the score of the
\((b+1)\)-st negative. Admitting only discussions at or above this threshold excludes the whole boundary tie.
Here \(b=802\) for \(N=4{,}011\). For each component we selected the earliest epoch maximizing \(H/P\), where \(H\)
counts admitted discussions whose first nick is correct and \(P\) counts \emph{all} positive validation discussions.
Neither presence F1 nor yield in the first 100 admissions determined the epoch. The latter counts
correct top-ranked names in the first 100 distinct admitted discussions and requires 100 entries.
Training stopped after four successive epochs without improvement or at epoch 20 (Table~\ref{tab:epochs}).

\begin{table}[H]
  \centering\small
\caption{Reference fits by training role (EL: full; EK: nested). Only the selected checkpoint from each nonzero-weight fit enters the registered ensemble (3GT). EL1 is the diagnostic fit.}
  \label{tab:epochs}
  \begin{tabular}{@{}llrrl@{}}
    \toprule
    Training role & Seed & Selected & Completed & Registered weight \\
    \midrule
    EL1 (full) & 20260520 & 14 & 18 & 0 (stability diagnostic) \\
    EL2 (full) & 20260521 & 10 & 14 & 0.66 \\
    EK1 (nested) & 20260520 & 7 & 11 & 0.085 \\
    EK2 (nested) & 20260521 & 9 & 13 & 0.17 \\
    EK3 (nested) & 20260522 & 9 & 13 & 0.085 \\
    \bottomrule
  \end{tabular}
\end{table}

For output \(u\) (group or a specific nick), let \(s_j(u)\) be the sigmoid score from fitted component \(j\).
The registered score is
\begin{equation}
  \label{eq:registered}
  s(u)=0.66s_{\rm EL2}(u)+0.34\,[0.25s_{\rm EK1}(u)+0.50s_{\rm EK2}(u)+0.25s_{\rm EK3}(u)].
\end{equation}
We blended the component scores without applying their individual thresholds, then used the same
whole-tie rule on the ensemble's validation group scores. The resulting threshold is \(0.27863883972167974\). Scores stored in 32-bit floating point are widened before comparison with this 64-bit cutoff. Rounding the cutoff back to 32 bits would admit the excluded tie.
The nick with the largest blended nick score ranks first (ties in lexicographic order of lowercased nick); admitted discussions are sorted by decreasing
group score, breaking ties by discussion identifier. This threshold selection bounds the observed validation FPR; it does not calibrate the probability that a suggestion is correct. Figure~\ref{fig:task} distinguishes these two outputs.

For the matched controls, Table~\ref{tab:matched-fits} gives the selected epochs in the same role
order as Eq.~\ref{eq:registered}. Training allocations and blend weights remained unchanged.
\begin{table}[H]
\centering\small
\caption{Control checkpoints and ensemble thresholds chosen on validation. EL2 uses full training;
EK1--3 use nested training. Thresholds were transferred without rounding.}
\label{tab:matched-fits}
\begin{tabular}{@{}lrrrrr@{}}
\toprule
Model & EL2 & EK1 & EK2 & EK3 & Threshold \\
\midrule
No relation biases & 14 & 7 & 9 & 9 & 0.27895510196685797 \\
Pooled with text vectors & 7 & 5 & 7 & 12 & 0.40217322111129766 \\
Pooled, scalar features only & 16 & 14 & 12 & 6 & 0.44511264562606817 \\
\bottomrule
\end{tabular}
\end{table}

\subsection{Text representation and objective}

The frozen encoder is \texttt{deepvk/USER-bge-m3}, revision \texttt{0cc6cfe48e26} \citep{deepvkuserbgem3}.
The model card describes a Universal Sentence Encoder for Russian (USER), without published evaluation on other languages at that revision. Its reference recipe selects the first classification token and normalizes the vector to unit Euclidean norm. Comment cleaning preserves case and expressive punctuation; we lowercased local names to match them to the credit.
For the ranker we instead took a masked mean of token states without unit normalization, producing
1,024 coordinates. We did not compare the two pooling rules. We kept every comment, padded inputs
by batch and capped each comment at 512 tokens; we did not measure what fraction exceeded the cap.
Each attention layer has a 768-dimensional feed-forward hidden layer between its 192-dimensional
input and output.

The 34 comment features are specified in Appendix~\ref{app:features}.
Row and nick classification losses average over valid entries in a minibatch. A discussion with more
rows or participants thus contributes more entries to the respective term, unlike a per-discussion
mean. This weighting is a property of the objective, not evidence that it caused the long-negative errors.

All sums in the loss are over one minibatch \(G\) of discussions; class weights, in contrast, are computed
once using the entire training set for the fit's role. For unit \(t\) (group, row or nick), the
positive-class weight is \(\alpha_t=N_t^-/\max(1,N_t^+)\), with \(N_t^-\) and \(N_t^+\) the negative
and positive counts. The units are discussions, valid rows of positive-weight discussions, and distinct nicks
within each discussion, respectively. A positive example receives weight \(\alpha_t\) and a negative one weight one.
Write \(\operatorname{BCE}_\alpha(\ell,y)=-\alpha y\log\sigma(\ell)-(1-y)\log(1-\sigma(\ell))\)
for binary cross-entropy on logit \(\ell\) and binary label \(y\).
For discussion \(g\), \(y_g\) is its presence label, \(\ell_g\) its group logit, and \(w_g\) its nonnegative sample
weight (one for every training discussion). Let \(q_g=y_g\sigma(\ell_g)+(1-y_g)(1-\sigma(\ell_g))\) be the
score assigned to the observed class. With focal exponent \(\gamma=0.75\), the group term in Equation~\ref{eq:hdagr-loss} is
\begin{equation}
\label{eq:group-loss}
  \mathcal L_{\mathrm{group}}
  =
  \frac{\sum_{g\in G} w_g\,\operatorname{BCE}_{\alpha_{\mathrm{grp}}}(\ell_g,y_g)
                [\max(0,1-q_g)]^{\gamma}}
       {\max(1,\sum_{g\in G} w_g)}.
\end{equation}
Binary masks \(m^{(r)}_{g,i},m^{(n)}_{g,j}\) are one for a valid row \(i\) or nick \(j\), zero for padding.
Their binary labels are \(y^{(r)}_{g,i},y^{(n)}_{g,j}\); logits are as in Equation~\ref{eq:hdagr-heads}.
The sums cover all row or nick slots across \(G\), not a mean of per-thread means. With positive-class
weights \(\alpha_r,\alpha_n\),
\begin{equation}
\label{eq:row-nick-losses}
\begin{aligned}
\mathcal L_{\mathrm{row}}
&=\frac{\sum_{g,i}m^{(r)}_{g,i}\operatorname{BCE}_{\alpha_r}(\ell^{(r)}_{g,i},y^{(r)}_{g,i})}
        {\max(1,\sum_{g,i}m^{(r)}_{g,i})},\\
\mathcal L_{\mathrm{nick}}
&=\frac{\sum_{g,j}m^{(n)}_{g,j}\operatorname{BCE}_{\alpha_n}(\ell^{(n)}_{g,j},y^{(n)}_{g,j})}
        {\max(1,\sum_{g,j}m^{(n)}_{g,j})}.
\end{aligned}
\end{equation}

Let \(R_g\) be the valid row indices of any discussion \(g\), including negatives. For each positive
discussion \(g\in G_+=\{g\in G:y_g=1\}\), \(P_g\subseteq R_g\) contains all its positive rows.
The listwise target gives those rows equal mass. Its predicted distribution uses the logits of
\emph{all} valid rows in that discussion:
\begin{equation}
\label{eq:listwise-loss}
  p_{g,i}=\frac{\exp(\ell^{(r)}_{g,i})}{\sum_{k\in R_g}\exp(\ell^{(r)}_{g,k})},\qquad
  \mathcal L_{\mathrm{list}}
  =-\frac{1}{|G_+|}\sum_{g\in G_+}\frac{1}{|P_g|}\sum_{i\in P_g}\log p_{g,i}.
\end{equation}
\Needspace{7\baselineskip}
For the mixed groups \(G_{\pm}=\{g\in G_+:R_g\setminus P_g\ne\varnothing\}\subseteq G_+\),
let \(H_g\) contain the \(\min(8,|R_g\setminus P_g|)\) negative rows with highest row logits.
With \(\operatorname{softplus}(z)=\log(1+e^z)\), the implementation first averages within each group and then across groups:
\begin{equation}
\label{eq:pairwise-loss}
  \mathcal L_{\mathrm{pair}}
  =\frac{1}{|G_{\pm}|}\sum_{g\in G_{\pm}}
  \frac{1}{|P_g||H_g|}\sum_{i\in P_g}\sum_{j\in H_g}
  \operatorname{softplus}\!\left(-\left(\ell^{(r)}_{g,i}-\ell^{(r)}_{g,j}\right)\right).
\end{equation}

Let \(G_-\) be the set of all-negative groups in the minibatch and \(m_-=-0.8\) the negative-group logit margin. The
three false-positive-oriented penalties are
\begin{equation}
\label{eq:negative-losses}
\begin{aligned}
  \mathcal L_{\mathrm{neg\_group}}&=|G_-|^{-1}\sum_{g\in G_-}\operatorname{softplus}(\ell_g),\\
  \mathcal L_{\mathrm{neg\_row\_max}}&=|G_-|^{-1}\sum_{g\in G_-}
      \operatorname{softplus}\!\left(\max_{i\in R_g}\ell^{(r)}_{g,i}\right),\\
  \mathcal L_{\mathrm{neg\_margin}}&=|G_-|^{-1}\sum_{g\in G_-}
      \operatorname{softplus}(\ell_g-m_-).
\end{aligned}
\end{equation}
When no discussion in a minibatch qualifies for a term, that term is zero. Before taking a row
maximum, computing a listwise log-softmax or selecting hard negatives, the implementation masks
excluded logits with the finite value \(-10^4\). Padded positions are not candidates.

We stored the frozen vectors in 16-bit floating point (FP16), keyed by cleaned text and encoder revision.
An independent check recomputed all 34 scalar means and scales on each training allocation.
On the training examples checked, gradients for the smile-count feature were nonzero. We did not
measure its effect on accuracy.
Fits used Adam with decoupled weight decay (AdamW; constant learning rate \(5\times10^{-4}\), weight
decay 0.012, gradient norm clipped at 2.0), bfloat16 (BF16) mixed precision and up to 28 whole discussions per minibatch.
We scored each fit from its selected checkpoint.

\subsection{Participant-pooling controls}
\label{app:pooled}
Both controls use the same role-standardized scalars \(a_i\), local name membership, padding masks
and objective as HDAGR. The scalar projection and the mean within each name follow the same recipe
as in the reference model, but the ranker weights are fitted anew. Unlike Eq.~\ref{eq:row-state},
the pooled model transforms the text vector before adding it to the scalar projection. For comment
\(i\) with frozen vector \(e_i\), the row state is
\[
 u_i=A_s\bigl(\operatorname{LN}_{34}(a_i)\bigr)
       +D\bigl(\phi(\operatorname{LN}_{192}(A_t(e_i)))\bigr).
\]
Here \(A_s\) and \(A_t\) are affine maps of widths \(34\to192\) and \(1024\to192\); the subscript of layer normalization
is its width. As in Eq.~\ref{eq:row-state}, \(\phi\) is the Gaussian error linear unit and \(D\) is
dropout (0.12 during training, off at evaluation). Only the text branch is normalized and activated
after its projection; there is no transformation of the sum. The scalar-only control omits the entire
second term. With and without this branch the model has 392,519 and 195,335 parameters,
respectively, excluding the frozen encoder.

Let \(v_n\) be the mean of \(u_i\) over comments with local name \(n\). There are no global tokens
or attention layers. The row head concatenates \(u_i\) with \(v_{n_i}\) for its own name, normalizes
the 384 coordinates and maps them affinely to one logit. The name head applies, in order, layer
normalization to \(v_n\), a \(192\to192\) affine map, \(\phi\), a second layer normalization and
a \(192\to1\) affine map. The presence head concatenates four vectors in order: the mean and
coordinatewise maximum of the row states, then the mean and coordinatewise maximum of the
\emph{unprojected} name states \(v_n\). Means exclude padding; maxima mask it with \(-10^4\).
The resulting 768-vector passes through layer normalization, a \(768\to192\) affine map, \(\phi\),
dropout and a \(192\to1\) affine map. The scalar-only version keeps all three heads.

\clearpage
\section{Observed comment features}
\label{app:features}
The table lists the inputs in the fitted model's column order. Each column, including indicators,
is standardized using the mean and population standard deviation of that fit's training rows;
a standard deviation below \(10^{-6}\) is replaced by one. For counts and time differences, write \(L(x)=\log(1+\max(0,x))\). A flag is one when its stated condition holds, zero otherwise.
No credit, model prediction or manual annotation contributes to these features.

\begin{table}[H]
\centering\small
\caption{All 34 comment-level features as used in the reported fits. Grouped entries represent distinct columns in the listed order.}
\label{tab:features}
\begin{tabularx}{\linewidth}{@{}P{0.85cm}P{2.50cm}Y@{}}
\toprule
No. & Feature and source & Value before standardization; missing or boundary rule \\
\midrule
1 & Relative position, thread & Chronological row index from zero divided by \(m_g-1\); zero for a singleton. \\
2--4 & Counts, thread & \(L\) of thread length, number of distinct local nicks, and number of rows by this row's nick, respectively. All observed rows count. \\
5--6 & Participation, nick & First and last occurrence of this nick in this thread. Both flags are one for a single occurrence. \\
7--8 & Rating, comment record & Numeric value (stored rating divided by 100), then missing flag: a stored zero gives \((0,0)\); a missing value gives \((0,1)\). The commenter rates the work from 1 to 10; code 11 denotes a paid comment and gives \((0.11,0)\). \\
9--11 & Gender category, comment record & Three indicators for source-coded male, female or unknown. Missing or unrecognized values map to unknown; these are not verified demographic attributes. \\
12--13 & Time, thread & \(L\) of seconds since the previous and first comment, respectively. Timestamps are required. Both deltas are zero on the first row; ties use record order. \\
14--15 & Length, comment text & \(L\) of character counts before and after cleaning. Absent raw text is empty; cleaned length includes the explicit empty-text marker when emitted. \\
16--21 & Flags, text cleaner & Cleaned text was empty before inserting its marker; markup detected; web address; email address; quotation; smile. Undetected patterns are zero. \\
22--24 & User-icon tags, comment HTML & Whether any tag contains \texttt{user\_male} or \texttt{user\_female}, ignoring case; \(L\) of the two tag counts in that order. All three are zero if neither occurs. \\
25--27 & Counts, text cleaner & \(L\) of the number of detected smile tokens (markup or text), digit runs of at least five characters replaced, and transliteration replacements, respectively. The smile list is required: empty gives zero, missing is invalid. With no long digit runs, channel 26 is zero. Transliteration was disabled, so channel 27 is always zero. \\
28--34 & Position bins, thread & Seven mutually exclusive flags: singleton, first, four interior position bands, last. Interior cutoffs on relative position are \(0.25,0.50,0.75\); a cutoff belongs to the upper band. Endpoints take precedence. \\
\bottomrule
\end{tabularx}
\end{table}

The cleaner substitutes \texttt{[USER\_MALE]} and \texttt{[USER\_FEMALE]} for the two tag types.
Replacing a whole quotation can remove a marker without changing the count. In models with text
vectors, surviving markers are part of the text supplied to the encoder. Smileys are detected separately.

Ratings and gender categories come from the comment record, not from a profile, in both credited
training discussions and uncredited review targets. An extraction error produced the stored zeros.
We trained and tested the models with the ratings as recorded. We recovered only some of the
original ratings and evaluated the fitted models with those corrections on validation only.
The effect on test performance is unknown.
Treating the paid-comment code as a number can encode a platform convention rather than degree
of approval. No matched exclusion study has established whether this or the gender-coded inputs
help, harm, or transfer to a different source.

\clearpage
\section{Corpus profile and prior exposure}
\label{app:exposure}
Table~\ref{tab:profile} weights discussions equally in the first two distributions and linked components equally in the last.

\begin{table}[H]
\centering\small
\caption{Discussion and component sizes. Each triple is the median, 95th percentile and maximum (nearest-rank quantiles).}
\label{tab:profile}
\begin{tabular}{@{}lrrr@{}}
\toprule
Split & Comments per thread & Names per thread & Threads per component \\
\midrule
Training & 15 / 116 / 1,310 & 15 / 112 / 1,216 & 1 / 10 / 603 \\
Validation & 16 / 121 / 1,694 & 15 / 118 / 1,607 & 1 / 10 / 393 \\
Test & 16 / 116 / 1,198 & 15 / 113 / 1,108 & 1 / 10 / 312 \\
\bottomrule
\end{tabular}
\end{table}

\paragraph{Language screen.}
We sampled 1,000 of the 4,100,802 comments uniformly without replacement (seed 20261204). After
removing markers inserted by the text cleaner, 685 had fewer than 20 letters and were not classified.
On the other 315, two detectors (\texttt{langid} 1.1.6 and \texttt{langdetect} 1.0.9
\citep{lui2012langid,danilak2021langdetect}) agreed on Russian for 269 and on another language for nine;
37 did not yield matching codes. These are automatic labels for the longer sampled comments, not a
language distribution for all comments or for individual speakers.

\paragraph{Gender field and user-icon tags.}
Table~\ref{tab:metadata} compares comments under the matching name with other comments in the same
positive training threads. We did not verify whom an icon referred to, isolate the contribution of
either input to identification, or compare error rates across demographic groups.

\begin{table}[H]
\centering\small
\caption{Recorded gender categories and HTML tags for male or female user icons. Percentages use the
comment total in each column. A comment can have both a recorded category and an icon tag; a commenter can contribute more than once.}
\label{tab:metadata}
\begin{tabular}{@{}lrr@{}}
\toprule
Positive training discussions only & Matching-name rows & Other rows \\
\midrule
All comments & 87,667 & 2,489,042 \\
Recognized gender category in comment record & 61.03\% & 73.87\% \\
User-icon tag present in comment HTML & 3.56\% & 2.94\% \\
\bottomrule
\end{tabular}
\end{table}

\begin{table}[H]
\centering\small
\caption{Overlap between the 12,500 test discussions and two earlier sets, by identifier without
using model scores. The categories are disjoint; training takes precedence over evaluation.}
\label{tab:exposure}
\begin{tabularx}{\linewidth}{@{}Yr@{}}
\toprule
Earlier role by discussion identifier & Discussions \\
\midrule
Training in either set & 8,651 \\
Validation or test only, never training in either set & 1,128 \\
In neither set by identifier & 2,721 \\
\bottomrule
\end{tabularx}
\end{table}
Of the 2,721 discussions not found by identifier (Table~\ref{tab:exposure}), 1,881 shared a linked
author component with a discussion found in an earlier set. The other 840 had no such link in
this corpus; that does not verify previously unseen creators.

A separate check for a planned independent test of 12,500 discussions (8,301 positives) excluded
previously used discussions and linked authors. It found only 63 eligible positives from
62 components, not a subset of the 2,721 unmatched identifiers above. No interim scoring was performed.

\Needspace{12\baselineskip}
\section{Matched controls: abstention and late candidates}
\label{app:matched-diagnostics}
\begin{table}[H]
\centering\small
\caption{Positive abstentions and late-arriving names at each model's fixed threshold. A late match
means at least 100 \emph{distinct names} appeared before the matching one, not merely 100 comments.
Correct first includes admission and a matching top rank.}
\label{tab:matched-diagnostics}
\begin{tabular}{@{}lrrrr@{}}
\toprule
& \multicolumn{2}{c}{Abstained / all positives} & \multicolumn{2}{c}{Correct first / late positives}\\
\cmidrule(lr){2-3}\cmidrule(l){4-5}
Model & Validation & Test & Validation & Test\\
\midrule
HDAGR & 976/8,489 & 875/8,301 & 119/197 & 122/179 \\
No relation biases & 982/8,489 & 924/8,301 & 116/197 & 124/179 \\
Pooled with text vectors & 1,191/8,489 & 1,029/8,301 & 116/197 & 116/179 \\
Pooled, scalar features only & 3,306/8,489 & 3,122/8,301 & 43/197 & 25/179 \\
\bottomrule
\end{tabular}
\end{table}

\section{Validation stability and exploratory blends}
\label{sec:exploratory}
\paragraph{Full-set fits.}
At their own validation thresholds, the two full-set fits identified 6,425 (EL2) and 6,470 (EL1)
of 8,489 positives; the fixed ensemble identified 6,525. The paired EL2-minus-EL1 difference was
\(-0.53\) percentage points (95\% interval, \(-1.16\) to \(+0.16\); 1,000 resamples of 2,538
linked components, seed 20260610, fitted decisions fixed). Each fit identified all of its first
100 admissions correctly, but the two sets of discussions did not overlap. Neither fit
had a tie at the 100th score. This comparison of two
fixed fits does not estimate variability across retraining.

\paragraph{Exploratory mixtures.}
After the registered test had been reported, an exploratory search compared 107 combinations of the five
already selected checkpoints on validation alone. Selecting a threshold for each blend gave the same 802/4,011 false admissions. The selected four-component mixture (EL1/EL2/EK2/EK3: 0.375/0.375/0.125/0.125) identified
6,627/8,489 positives versus 6,525/8,489 for registered 3GT: 102 more correct identifications in total. On long negative threads false
admissions rose from 39/91 to 42/91; both queues had 99/100 correct at the head. This is a selected
validation difference, not a held-out gain \citep{cawley2010selection}.

An exploratory error analysis of that four-component mixture, on those same validation discussions, found that it
ranked the matching nick first on 466 of its 902 abstentions on positives. Ranking was already correct;
their blended group scores fell below its threshold (approximately 0.28214).
Simply lowering that threshold enough to admit all 466 would also admit 4,008/4,011 negatives.
The 466 do not describe the registered test ensemble or an achievable gain at the fixed FPR budget.
In an exploratory five-fold check that reselected the blend and its threshold with one author fold omitted,
the reselected blend identified 6,613/8,489 positives across the omitted folds, compared with 6,528/8,489 for the fixed blend with its threshold reselected using the other four validation folds. Both rules admitted 805/4,011
negatives (20.07\%). The full validation set had already been used to select the component checkpoints. These folds check sensitivity to the blend choice, not independent generalization.

\end{document}